\RequirePackage{fix-cm}
\documentclass[11pt]{article}
\ifdefined\pdfminorversion\pdfminorversion=7\relax\fi
\usepackage[preprint]{acl}

\usepackage{iftex}
\ifPDFTeX
  \usepackage{times}
  \usepackage{latexsym}
  \usepackage[T1]{fontenc}
  \usepackage[utf8]{inputenc}
  \usepackage[scaled=0.92]{helvet}
  \usepackage{inconsolata}
\else
  \usepackage{fontspec}
  \IfFontExistsTF{texgyretermes-regular.otf}{%
    \setmainfont{texgyretermes}[
      Extension=.otf, UprightFont=*-regular, BoldFont=*-bold,
      ItalicFont=*-italic, BoldItalicFont=*-bolditalic
    ]
  }{\setmainfont{TeX Gyre Termes}}
  \IfFontExistsTF{texgyreheros-regular.otf}{%
    \setsansfont{texgyreheros}[
      Extension=.otf, UprightFont=*-regular, BoldFont=*-bold,
      ItalicFont=*-italic, BoldItalicFont=*-bolditalic, Scale=0.92
    ]
  }{\setsansfont{TeX Gyre Heros}[Scale=0.92]}
\fi

\usepackage{microtype,placeins,stfloats,pifont}
\usepackage{graphicx,booktabs,tabularx,amsmath,amssymb,multirow}
\usepackage{xcolor,colortbl,enumitem}
\newcommand{\figfont}{\fontfamily{lmtt}\selectfont}
\newcommand{\ogbtag}[2]{\begingroup\setlength{\fboxsep}{1.4pt}%
  \colorbox{#1!13}{\textcolor{#1!53!black}{\footnotesize\figfont\bfseries #2}}\endgroup}

\title{OpenGradeBench: A Teacher-Rubric Benchmark for Multimodal\\Open-Ended Response Grading}
\newcommand{\EduIndex}[1]{\kern.065em\raisebox{.86ex}{\fontsize{7.3}{8}\selectfont #1}}
\author{Hehao Qin\EduIndex{1,3,*}\hfil
  Zhuo Sun\EduIndex{1,*}\hfil
  Rui Su\EduIndex{1,\textdagger}\hfil
  Yang Yang\EduIndex{1}\hfil
  Guanjun Jiang\EduIndex{1}\hfil
  Ni Ji\EduIndex{2}}
\newcommand{\EduAffiliations}{%
  \EduIndex{1}\,Qwen Business Unit of Alibaba\quad
  \EduIndex{2}\,Chinese Institute for Brain Research, Beijing\quad
  \EduIndex{3}\,Peking University}
\hypersetup{pdftitle={OpenGradeBench: A Teacher-Rubric Benchmark for Multimodal Open-Ended Response Grading},
  pdfauthor={Hehao Qin, Zhuo Sun, Rui Su, Yang Yang, Guanjun Jiang, Ni Ji}}

\begin{document}
\makeatletter
\renewcommand{\@maketitle}{%
  \vbox to \titlebox{%
    \hsize\textwidth\linewidth\hsize
    \vskip -21pt
    \hbox{\raisebox{6.2pt}{\includegraphics[width=142bp]{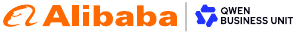}}%
      \hspace{13bp}\includegraphics[width=10mm]{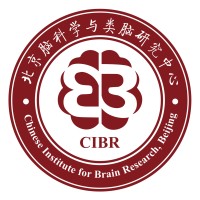}%
      \hspace{8bp}\raisebox{1.15bp}{\includegraphics[width=9.2mm]{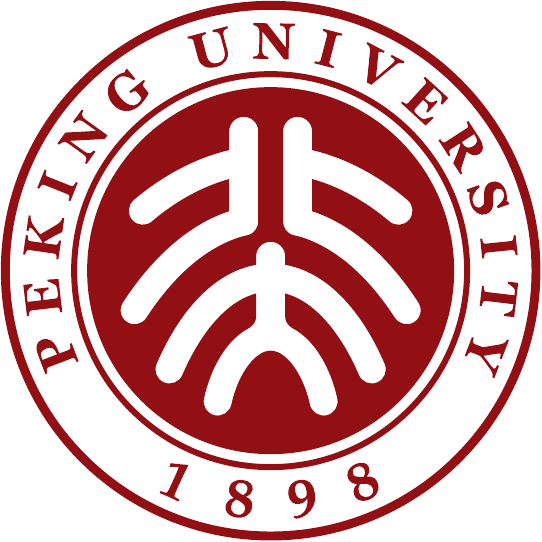}}}%
    \vskip 14pt
    {\centering\Large\bfseries\@title\par}%
    \vskip 14pt
    \nointerlineskip
    \hbox to \textwidth{\hspace{0.8em}\fontsize{10.25}{13}\selectfont\bfseries\@author\hspace{0.8em}}%
    \vskip 7pt
    \nointerlineskip
    \hbox to \textwidth{\hfil\fontsize{10}{12}\selectfont\EduAffiliations\hfil}%
    \vskip 4pt
    \nointerlineskip
    \hbox to \textwidth{\hfil\small\textsuperscript{*}\,Equal contribution.\hfil}%
    \vskip 2pt
    \nointerlineskip
    \hbox to \textwidth{\hfil\small\textsuperscript{\textdagger}\,Corresponding author.\hfil}%
    \vfil}
  \noindent\begin{minipage}{\textwidth}\centering
  \includegraphics[width=0.98\textwidth]{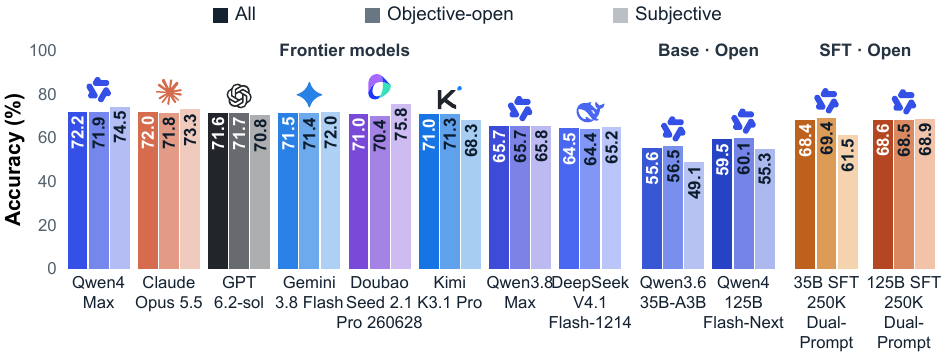}
  \captionsetup{type=figure}\caption{\textbf{Grading accuracy on OpenGradeBench.} Exact verdict accuracy on 1,302 answered targets (1,141 objective-open and 161 subjective slots). Left and center groups show frontier and base models; orange bars on the right mark our 35B/125B graders after 250K dual-prompt SFT (same Open prompt before and after training).}
  \label{fig:pub}
  \end{minipage}\par
}
\makeatother
\maketitle

\begin{abstract}
Evaluating open-ended responses is central to LLM-as-a-Judge systems, process reward modeling, and educational grading. Valid answers can differ in both reasoning and content: a student may pose a different valid question about a chart, defend an unexpected position, or identify only one of two emotions in a poem. Comparing the response with a single solution cannot reliably distinguish these cases. We introduce \textbf{OpenGradeBench}, a reference-free benchmark for grading handwritten Chinese K--12 responses from images. Its nine-subject taxonomy organizes 45 answer operations into three task families, where experienced teachers use curriculum guides to link four verdicts (\ogbtag{green}{correct}, \ogbtag{red}{incorrect}, \ogbtag{blue}{partially correct}, and \ogbtag{gray}{unanswered}) to credited evidence, errors, and omissions. On 1,302 answered targets with OCR and layout permitted, the best-performing model achieves 72.2\% accuracy. Across the two base models, rubric proposal and application account for 603 of 798 stage-attributed disagreements (75.6\%). To address this gap, we propose a \textbf{rubric-first} grading framework in which the grader first proposes explicit item-specific scoring rubrics and then verifies the student's response point by point against each criterion to assign calibrated credit. Building on this framework, we construct a 250K mixed training dataset (158K open-response and 92K determinate examples) and train compact 35B and 125B graders. With the same open-response prompt before and after training, accuracy rises from 55.6\% to 68.4\% at 35B and from 59.5\% to 68.6\% at 125B. Code and data: {\small\url{https://anonymous.4open.science/r/OpenGradeBench}}.
\end{abstract}

\section{Introduction}
\label{sec:introduction}

Evaluating open-ended responses is a foundational challenge for LLM-as-a-Judge systems, process reward modeling (PRM), and real-world decision making, where high-stakes tasks routinely admit diverse reasoning paths, multiple valid solutions, and partial credit \citep{zheng-etal-2023-judging,chen-etal-2024-mllmjudge,hashemi-etal-2024-llmrubric}. While automated verifiers reliably check a final answer against a single canonical target or an executable unit test \citep{cobbe-etal-2021-training,chen-etal-2021-evaluating}, open-ended judging requires deciding which variations preserve meaning and which omissions alter the score. For a multimodal judge, even identifying the scorable unit requires interpreting a cluttered page where one handwritten derivation may support multiple answers or several lines of prose may address one requirement. Authentic handwritten K--12 schoolwork brings all of these challenges together on a single page.

\begin{figure}[!t]
\centering
\includegraphics[width=0.94\linewidth]{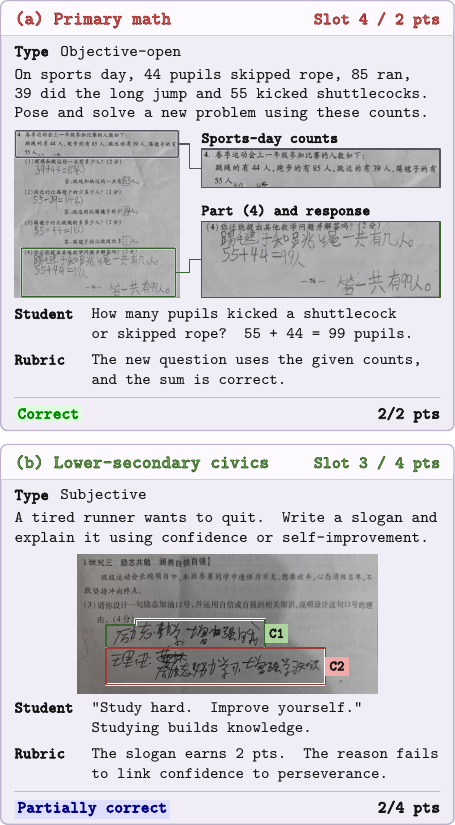}
\caption{\textbf{Representative Chinese K--12 open-ended items from OpenGradeBench.} \textbf{(a)} An objectively scorable open math task accepting multiple valid questions and computations. \textbf{(b)} A subjective/hybrid civics task requiring partial-credit rubric verification.}
\label{fig:intro-examples}
\end{figure}

In classroom grading, written exercises span three distinct regimes: \emph{determinate objective} items admit a unique canonical result up to mathematical or semantic equivalence; \emph{objectively scorable open} items allow multiple valid responses verifiable against explicit task constraints and disciplinary rules; and \emph{subjective} items require item-specific scoring rubrics evaluating relevance, completeness, and reasoning adequacy. Focusing on the two open-ended regimes, curriculum experts organize 45 student answer operations into three task families---\textbf{Language-Learning}, \textbf{Logic-Reasoning}, and \textbf{Scoring-Point}. Consider the objectively scorable open mathematics item in Figure~\ref{fig:intro-examples}a: formulating the question from the sports-day table is open, yet once the student poses a valid problem, solving it becomes objective and verifiable ($55+44=99$). A grader that derives one canonical expression and compares final answers fails whenever a student poses an equally valid alternative.

A second difficulty arises on subjective items where a response satisfies only some stem-derived scoring criteria (Figure~\ref{fig:intro-examples}b). A student who designs a relevant cheering slogan but provides an unsupported justification fulfills only one scoring point of the civics prompt, earning two of four points. A binary comparison erases that distinction. We therefore extend \ogbtag{green}{correct}, \ogbtag{red}{incorrect}, and \ogbtag{gray}{unanswered} with \ogbtag{blue}{partially correct}, recording the exact handwritten evidence that warrants credit.

Our \textbf{rubric-first} framework routes each answer unit according to what the grader must verify. A determinate item requires an equivalent result; an objectively scorable open item requires a valid instance satisfying explicit constraints; and a subjective item requires evidence of relevance and completeness against item-specific criteria. These requirements frequently coexist within one response, and the distinction matters critically during training: a mixture dominated by determinate exercises rewards returning binary judgments on attempted work, allowing aggregate accuracy to rise even as the model loses the ability to recognize valid but incomplete responses.

We organize both our benchmark and modeling around these decisions. Teachers first specify the evidence required by each task and then locate where that evidence appears in the student's handwriting. This \textbf{rubric-first then judge} framework lets us ask whether graders recognize the same omissions, whether errors concentrate in particular operations, and how training shapes decisions on incomplete work. Our contributions are threefold:
\begin{itemize}[leftmargin=1.2em,itemsep=1.5pt,topsep=2pt]
  \item \textbf{Benchmark.} We introduce \textbf{OpenGradeBench}, evaluated on 660 multi-slot questions (1,302 answered targets) under a four-level curriculum taxonomy of 45 operations linking every scoring decision to handwritten evidence.
  \item \textbf{Diagnosis.} We compare 12 graders across grading regimes, task families, and output budgets, tracing systematic rubric-proposal and application errors at the partial-credit boundary.
  \item \textbf{Training.} With the Open prompt held fixed, dual-prompt rubric-first SFT adds 167 correct verdicts at 35B and 118 at 125B, gains of 12.8 and 9.1 percentage points (Figure~\ref{fig:pub}, Table~\ref{tab:full}).
\end{itemize}

\begin{table*}[!t]
\centering\footnotesize
\setlength{\tabcolsep}{1.8pt}
\renewcommand{\arraystretch}{0.94}
\newcommand{\hasfeature}{\textcolor[HTML]{00A651}{\normalsize\ding{52}}}
\newcommand{\nofeature}{\textcolor{black}{\normalsize\ding{56}}}
\resizebox{\linewidth}{!}{%
\begin{tabular}{@{}lccccccc@{}}
\toprule
Feature & \href{https://aclanthology.org/S13-2045/}{\textcolor{black}{SciEntsBank}} & \href{https://doi.org/10.1016/j.neunet.2026.109199}{\textcolor{black}{SAS-Bench}} & \href{https://aclanthology.org/2026.emnlp-main.667/}{\textcolor{black}{ALICE}} & \href{https://aclanthology.org/2025.naacl-long.352/}{\textcolor{black}{DrawEduMath}} & \href{https://aclanthology.org/2025.mathnlp-main.6/}{\textcolor{black}{CHECK-MAT}} & \href{https://aclanthology.org/2026.findings-acl.466/}{\textcolor{black}{EduMARS}} & \textbf{OpenGradeBench}\\
\midrule
Input modality & Text & Text & Text & Image & Image & Image + Text & \textbf{Single Image}\\
Test-time ref/rubric-free & \nofeature & \nofeature & \nofeature & \nofeature & \nofeature & \nofeature & \hasfeature\\
Authentic handwriting & \nofeature & \nofeature & \nofeature & \hasfeature & \hasfeature & \hasfeature & \hasfeature\\
Multi-subject K--12 & \nofeature & \hasfeature & \nofeature & \nofeature & \nofeature & \hasfeature & \hasfeature\\
Lesson-plan taxonomy / ops & \nofeature & \nofeature & \nofeature & \nofeature & \nofeature & \nofeature & \hasfeature\\
4-way verdict w/ partial credit & \nofeature & \hasfeature & \hasfeature & \nofeature & \nofeature & \hasfeature & \hasfeature\\
Char-span credits/errors/omiss. & \nofeature & \nofeature & \nofeature & \nofeature & \nofeature & \nofeature & \hasfeature\\
Determinate retention companion & \nofeature & \nofeature & \nofeature & \nofeature & \nofeature & \nofeature & \hasfeature\\
\bottomrule
\end{tabular}}
\caption{\textbf{Benchmark protocols.} OpenGradeBench defines a reference-free single-image task across a nine-subject taxonomy, evaluated on 660 multi-slot questions (1,302 answered targets). Assisted evaluations in Table~\ref{tab:full} permit auxiliary OCR and layout inputs.}
\label{tab:positioning}
\end{table*}

\section{The OpenGradeBench Benchmark}
\label{sec:benchmark-construction}

Table~\ref{tab:positioning} positions OpenGradeBench against text-only and multimodal grading benchmarks: SciEntsBank/Beetle \citep{dzikovska-etal-2013-semeval}, SAS-Bench \citep{lai-etal-2026-sasbench}, ALICE \citep{sun-etal-2026-alice}, DrawEduMath \citep{baral-etal-2025-drawedumath}, CHECK-MAT \citep{khrulev-2025-check}, and EduMARS \citep{zhao-etal-2026-edumars}. To the best of our knowledge, OpenGradeBench is the first benchmark dedicated to teacher-authored rubrics for open-ended and subjective K--12 responses in which both the printed question stem and handwritten student solution appear on a single page without test-time references. Unlike text-only short-answer datasets or reference-supplied multimodal suites, this single-page design simultaneously tests a model's visual perception, problem solving, rubric formulation, and criterion-grounded scoring.

\subsection{Task Scope and Three-Family Taxonomy}
\label{sec:task-specification}

Concretely, OpenGradeBench defines a reference-free single-image grading task: the input is a single photograph of non-essay schoolwork containing both the question stem and the handwritten student response. The grader locates each scorable answer unit (\emph{slot}) and returns a verdict, evidence for credit, errors and omissions, and a score when a point scale is visible. The grader receives no gold answer or rubric. A question can have several independently graded slots.

Grading regimes describe what to check, whereas task families describe what students do. A slogan can be checked for presence and length, yet its relevance and supporting reason require rubric judgments. Curriculum specialists organize all 45 answer operations into \textbf{Scoring-Point}, \textbf{Language-Learning}, and \textbf{Logic-Reasoning} families, spanning 15 task groups and 177 subject--stage paths (with 14 wording-resolved paths; Appendix~\ref{app:taxonomy}). For example, a mathematical question with a unique result may award intermediate credit for a valid derivation, whereas an open request for one example can be graded by a single constraint. Answer uniqueness therefore does not determine whether partial credit is possible.

\begin{figure*}[!t]
\centering
\includegraphics[width=0.88\textwidth]{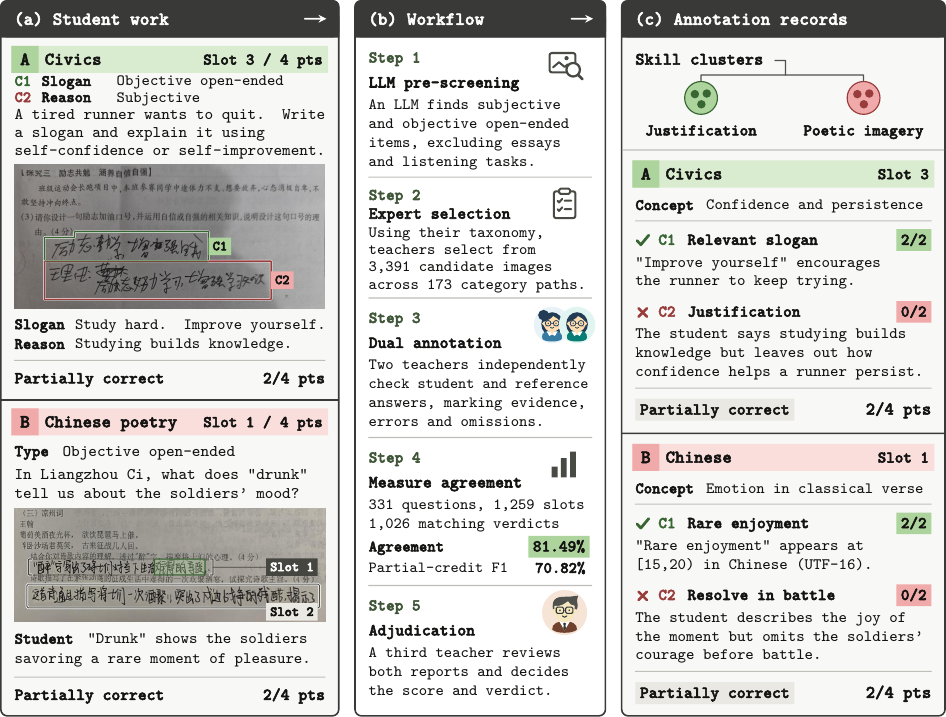}
\caption{\textbf{From handwriting to scoring decisions.} \textbf{(a)} Representative partially correct student responses in civics and classical poetry. \textbf{(b)} Five-stage screening, dual-teacher annotation, and adjudication workflow. \textbf{(c)} Structured annotation records linking scores to character-span evidence and unmet criteria.}
\label{fig:agent}
\end{figure*}

\subsection{Lesson-Plan Rubrics and Dual-Teacher Review}
\label{sec:annotation}

Figure~\ref{fig:agent} illustrates how raw homework images are converted into structured rubric records. Teachers derive required scoring points and acceptable alternatives directly from official curriculum guides rather than ad-hoc prompts. They verify the handwriting transcription, anchor credited evidence and explicit errors using zero-based UTF-16 character offsets, and log unmet requirements separately as omissions. In Figure~\ref{fig:agent}a and~\ref{fig:agent}c, the civics response supplies a valid slogan without explaining how confidence supports persistence, while the classical poetry response captures \emph{rare enjoyment} at UTF-16 span $[15,20)$ but omits the soldiers' resolve before battle. An answer earns \ogbtag{blue}{partially correct} when an independently creditable requirement is satisfied while another compulsory element is wrong or missing; an attempted but wholly invalid response is \ogbtag{red}{incorrect}, and an unattempted slot is \ogbtag{gray}{unanswered}.

To ensure reliability, two subject teachers independently annotate every candidate item before a third teacher adjudicates disagreements against the rubric (Figure~\ref{fig:agent}b). Measuring pre-adjudication agreement across 1,259 slots from 331 questions with distinct annotators and reviewer yields 81.49\% exact agreement ($\kappa=0.72$) and 70.82\% partial-credit F1, with partial credit accounting for 164 of 233 disagreements (70.39\%; Appendix~\ref{app:annotation}).

\subsection{Collection, Coverage, and Dataset Statistics}
\label{sec:dataset-composition}

An LLM screens homework images for open responses, and teachers exclude essays and listening tasks to select 3,391 candidates across 173 curriculum paths in two passes. The evaluated set comprises 660 questions with 2,632 slots; of 1,486 open-response targets, 184 are unanswered. In all, 636 questions contribute 1,302 answered target slots---1,141 objectively scorable open and 161 subjective---spanning Scoring-Point (500), Language-Learning (544), and Logic-Reasoning (258) families, with teacher verdicts of 480 correct, 285 incorrect, and 537 partially correct. All benchmark, task-group, five-stage attribution, and paired evaluations use this full set. Appendix~\ref{app:taxonomy} lists the 45-operation taxonomy.

\subsection{Diagnostic Evaluation Protocol}
\label{sec:evaluation-protocol}

We align predictions by reviewed slot order. Missing, misaligned and unparseable predictions count as errors. We evaluate exact verdict accuracy and partial-credit F1 on the 1,302 answered targets, treating partial credit as the positive class. We retain blanks for teacher agreement. Appendix~\ref{app:metrics} specifies formal metric definitions and the five-stage analysis of verdict disagreements.

\section{Rubric-First Grading Framework and Training}
\label{sec:grading-training}

Our end-to-end \textbf{rubric-first} framework combines: (1) a \emph{route-then-grade} paradigm that identifies each slot's regime and scoring criteria before judging handwriting; (2) a \emph{lesson-plan-guided data engine} distilling teacher rules into a 250K mixed multimodal corpus with structural QC; and (3) \emph{dual-instruction SFT} decoupling open-response rubric verification from binary determinate checking.

\subsection{Route-then-Grade Rubric-First Paradigm}
\label{sec:rubric-first-paradigm}

\begin{figure*}[!t]
\centering
\includegraphics[width=0.88\textwidth]{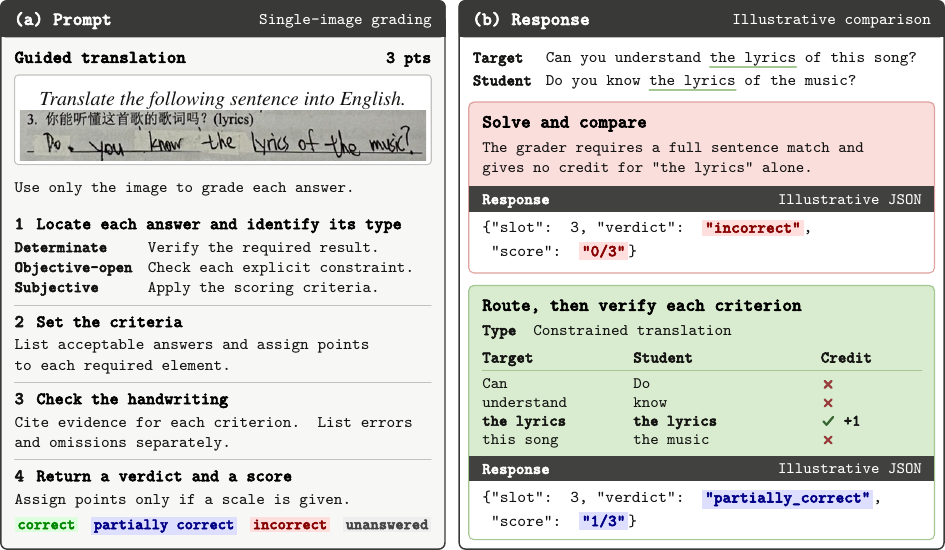}
\caption{\textbf{Routing and verification.} \textbf{(a)} Single-image rubric-first grading instruction separating type routing, criterion proposal, handwriting verification, and structured output. \textbf{(b)} Worked guided-translation trace showing how criterion-level verification recovers partial credit (\emph{the lyrics}) where solve-then-compare collapses to \emph{incorrect}.}
\label{fig:prompt_routing}
\end{figure*}

Route-then-grade decomposes each slot into four steps (Figure~\ref{fig:prompt_routing}a): \textbf{(1) Localization and routing} locates every scorable unit and classifies it as determinate, objective-open, or subjective; \textbf{(2) Criterion proposal} establishes the standard before reading student work---canonical target for determinate, explicit count/form/content constraints for objective-open, or item-specific criteria, alternatives, and weights for subjective items; \textbf{(3) Handwriting-grounded verification} checks writing criterion by criterion, separating credited spans, explicit errors, and omissions; and \textbf{(4) Calibrated aggregation} emits the four-way verdict and visible score. Partial credit requires an independently scorable subpart: on the guided translation in Figure~\ref{fig:prompt_routing}b, solve-then-compare rejects the sentence as \ogbtag{red}{incorrect} (0/3), whereas rubric-first verification credits \emph{the lyrics}, flags errors in modality, verb choice and reference, and assigns \ogbtag{blue}{partially correct} (1/3).

\subsection{Lesson-Plan-Guided Supervision Engine (250K)}
\label{sec:data-engine}

We scale supervision by prompting \texttt{Qwen3.8-Max} (thinking disabled) with curriculum grading rules on a separate homework collection, using privileged offline inputs (image, candidate OCR, boxes, and slot indices) to generate criteria, spans, errors, omissions, and verdicts. Automated structural QC enforces JSON validity, slot alignment, and evidence references (24,452 of 67,210 pilot records passed). Separately, we assemble our \textbf{250K mixed SFT corpus} of 157,647 open-response and 92,353 determinate records (Appendix Table~\ref{tab:data-engine}; prompt cards in Figure~\ref{fig:prompt-templates}).

\subsection{Regime-Aware SFT: Dual vs.\ Shared Instructions}
\label{sec:sft-training}

We fine-tune compact \textbf{Qwen3.6-35B-A3B} and \textbf{Qwen4-125B-Flash-Next} graders on identical 250K examples and targets under two instruction schemes (Appendix Table~\ref{tab:hyperparams}, Figure~\ref{fig:training}): \textbf{Shared-prompt SFT}, where all 250K records share one unified prompt; and \textbf{Dual-prompt rubric-first SFT}, where the 157.6K open-response records use the rubric-first open instruction while the 92.4K determinate records use a strict equivalence instruction. Holding examples and targets fixed isolates how regime separation governs partial-credit learning, and dual-prompt SFT alone suffices to lift compact graders to frontier-class accuracy.

\section{Experiments and Failure Diagnosis}
\label{sec:training-evaluation}

We benchmark 12 graders---eight frontier models, two compact Qwen base models, and their 250K dual-prompt SFT counterparts---and diagnose failures along four axes: task-family accuracy and Partial-F1 (Table~\ref{tab:full}), 12-group error profiling (Figure~\ref{fig:kp_matrix}), five-stage causal attribution (Figure~\ref{fig:stage_failures}), and token efficiency and candidate scaling across SFT prompt regimes (Figures~\ref{fig:token_acc}--\ref{fig:training_curves}).

\begin{table}[!t]\centering\scriptsize
\definecolor{ogbPurple}{HTML}{9560DE}
\setlength{\tabcolsep}{1.55pt}
\renewcommand{\arraystretch}{1.00}
\begin{tabular*}{\columnwidth}{@{\extracolsep{\fill}}lcccccc@{}}\toprule
& \multicolumn{2}{c}{Scoring criteria} & \multicolumn{2}{c}{Language} & \multicolumn{2}{c}{Logic} \\
\cmidrule(lr){2-3}\cmidrule(lr){4-5}\cmidrule(l){6-7}
Model & Acc. & F1 & Acc. & F1 & Acc. & F1 \\
\midrule
\multicolumn{7}{@{}l}{\emph{External models}} \\
\raisebox{-.18em}{\includegraphics[height=1em]{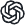}}\,GPT-6.2-sol & 69.40 & 72.58 & \cellcolor{ogbPurple!39}77.02 & \cellcolor{ogbPurple!15}75.77 & 64.34 & 49.23 \\
\raisebox{-.18em}{\includegraphics[height=1em]{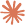}}\,Opus 5.5 & \cellcolor{ogbPurple!39}72.00 & 72.65 & 75.37 & 67.54 & \cellcolor{ogbPurple!15}64.73 & 45.61 \\
\raisebox{-.18em}{\includegraphics[height=1em]{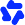}}\,Qwen4-Max & \cellcolor{ogbPurple!15}71.80 & \cellcolor{ogbPurple!39}74.09 & 76.10 & 72.94 & \cellcolor{ogbPurple!15}64.73 & 45.22 \\
\raisebox{-.18em}{\includegraphics[height=1em]{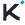}}\,Kimi K3.1 Pro & 70.40 & \cellcolor{ogbPurple!15}73.32 & 75.18 & 71.47 & 63.18 & 48.06 \\
\raisebox{-.18em}{\includegraphics[height=1em]{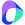}}\,Doubao 2.1 Pro & 67.80 & 70.75 & \cellcolor{ogbPurple!15}76.29 & 71.21 & \cellcolor{ogbPurple!39}66.28 & \cellcolor{ogbPurple!15}53.12 \\
\raisebox{-.18em}{\includegraphics[height=1em]{mark-qwen.pdf}}\,Qwen3.8-Max & 65.00 & 61.06 & 69.85 & 58.62 & 58.53 & 28.28 \\
\raisebox{-.18em}{\includegraphics[height=1em]{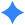}}\,Gemini 3.8 Flash & 69.20 & 70.15 & 76.10 & 71.83 & \cellcolor{ogbPurple!39}66.28 & \cellcolor{ogbPurple!39}54.55 \\
\raisebox{-.18em}{\includegraphics[height=1em]{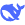}}\,DeepSeek V4.1 & 69.00 & 71.66 & 62.68 & 49.64 & 59.69 & 39.66 \\
\midrule
\multicolumn{7}{@{}l}{\emph{Base models}} \\
\raisebox{-.18em}{\includegraphics[height=1em]{mark-qwen.pdf}}\,Qwen3.6-35B & 51.40 & 39.66 & 60.85 & 47.58 & 52.71 & 22.92 \\
\raisebox{-.18em}{\includegraphics[height=1em]{mark-qwen.pdf}}\,Qwen4-125B & 56.00 & 47.21 & 63.97 & 44.27 & 56.98 & 30.00 \\
\midrule
\multicolumn{7}{@{}l}{\emph{Post-trained models (250K dual-prompt SFT)}} \\
\raisebox{-.18em}{\includegraphics[height=1em]{mark-qwen.pdf}}\,Qwen3.6-35B & 65.60 & 64.34 & 74.26 & 72.24 & 61.63 & 50.41 \\
\raisebox{-.18em}{\includegraphics[height=1em]{mark-qwen.pdf}}\,Qwen4-125B & 64.20 & 62.24 & 75.92 & \cellcolor{ogbPurple!39}77.22 & 61.63 & 47.24 \\
\bottomrule
\end{tabular*}
\caption{\textbf{OpenGradeBench results by task family (\%).} Acc.\ measures exact verdict agreement; F1 treats \emph{partially correct} as positive. Dark and light purple mark the two highest distinct scores per column, including ties.}
\label{tab:full}
\end{table}

\subsection{Overall Performance and Common Failure Patterns}
\label{sec:sota-eval}

\paragraph{Experimental setup.}
We compare eight external graders under the implicit instruction and four Qwen runs under the Open prompt, holding prompt and greedy decoding fixed for within-size Base--SFT pairs. All main evaluations---Figure~\ref{fig:pub}, Table~\ref{tab:full}, and the task-group, five-stage, length, and paired diagnostics (Figures~\ref{fig:kp_matrix}--\ref{fig:token_acc})---use the same 1,302 answered targets (500 Scoring criteria, 544 Language, 258 Logic; Figure~\ref{fig:kp_matrix} shows the 12 largest task groups). Runs permit auxiliary OCR/layout.

\paragraph{Common failure patterns across graders.}
Figure~\ref{fig:pub} and Table~\ref{tab:full} reveal three shared patterns:
\textbf{(1) Partial-credit bottleneck.} The highest observed accuracies come from \texttt{Qwen4-Max} (72.2\%, 940/1,302) and \texttt{Claude Opus 5.5} (72.0\%, 937/1,302), yet both miss over a quarter of slots. On \emph{Logic}, Partial-F1 trails accuracy sharply across frontier models (\texttt{Qwen3.8-Max}: 58.53\% Acc.\ vs.\ 28.28\% F1; \texttt{DeepSeek V4.1}: 59.69\% vs.\ 39.66\%; \texttt{Qwen4-Max}: 64.73\% vs.\ 45.22\%), suggesting difficulty distinguishing partial from full or no credit.
\textbf{(2) Task-family asymmetry.} Seven of eight frontier models peak in accuracy on constrained \emph{Language} tasks (69.85\%--77.02\%), followed by multi-point \emph{Scoring criteria} (65.00\%--72.00\%, led by \texttt{Opus 5.5} in Acc.\ and \texttt{Qwen4-Max} at 74.09\% F1), whereas \texttt{DeepSeek} peaks on \emph{Scoring criteria} (69.00\% vs.\ 62.68\% on \emph{Language}). All eight score lowest on \emph{Logic} (58.53\%--66.28\%).
\textbf{(3) Rubric-first SFT closes the gap.} After 250K dual-prompt SFT, \texttt{Qwen4-125B} beats every external model in \emph{Language} F1 (77.22\% vs.\ \texttt{GPT-6.2-sol}'s 75.77\%) and reaches 75.92\% accuracy; \texttt{Qwen3.6-35B} gains +24.68/+24.66/+27.49 F1 across the three families, shrinking its overall gap to \texttt{Qwen4-Max} from 16.6 to 3.8 points (12.7 to 3.6 at 125B).

\paragraph{Precision and recall.}
Across all 1,302 targets, partial-credit recall roughly doubles at 35B (27.00\% to 54.00\%) and 125B (30.17\% to 56.80\%). Precision rises at 35B (80.11\% to 82.86\%) but dips at 125B (80.20\% to 78.81\%), as false partial predictions increase from 36 to 60 and 40 to 82, respectively. Separating these effects matters when graders must avoid granting undeserved credit.

\subsection{Multi-Axis Failure Diagnosis and Efficiency}
\label{sec:failure_diagnosis}

\begin{figure}[!t]
\centering
\includegraphics[width=0.94\columnwidth]{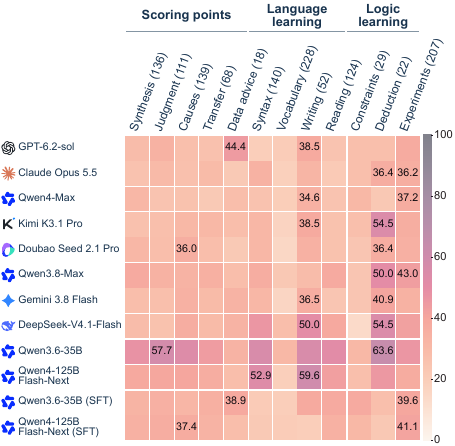}
\caption{\textbf{Error rates (\%) for the 12 largest task groups in the full evaluation set.} Darker cells show higher error; each row highlights its two highest rates. Base rows use Unified (35B) and Explicit (125B); SFT rows use 250K Dual.}
\label{fig:kp_matrix}
\end{figure}

\paragraph{Task-group error profiles.}
Among the 12 largest groups (Figure~\ref{fig:kp_matrix}), mean error peaks in deduction and modeling (40.2\%), followed by writing in context (38.9\%) and experimental inquiry (38.8\%), and is lowest in vocabulary (20.7\%). Error profiles correlate at mean Pearson $r=0.38$ across 66 pairs. At 35B, deduction errors fall from 14/22 to 6/22, while data-based advice errors rise from 6/18 to 7/18. Because base rows here use different prompts from SFT rows, we next turn to matched prompts to assess training effects.

\begin{figure*}[!b]
\centering
\includegraphics[width=0.86\textwidth]{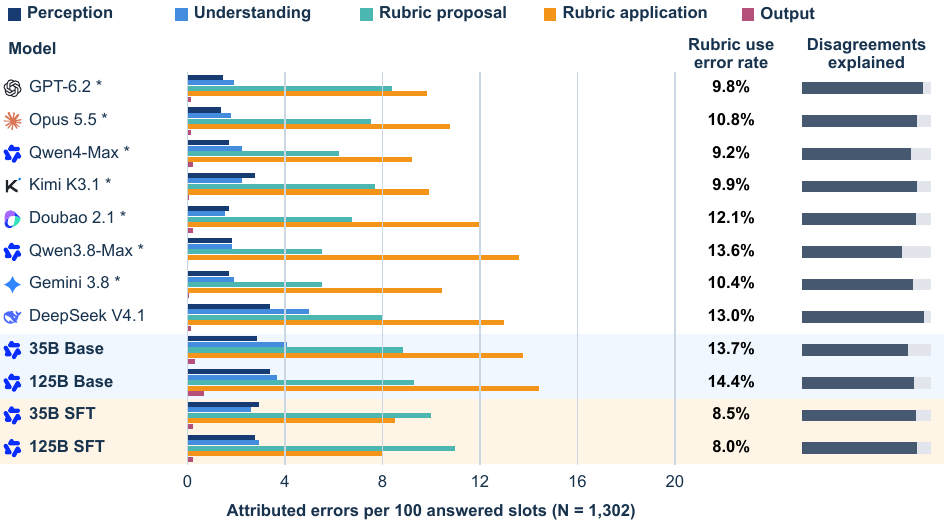}
\caption{\textbf{Five-stage failure attribution on OpenGradeBench.} Stage rates are normalized per 100 answered slots. The rubric-use column isolates errors in applying criteria to student writing; dark bars on the right show the fraction of substantive disagreements attributed to a stage (asterisks indicate partially reconstructed rationales).}
\label{fig:stage_failures}
\end{figure*}

\paragraph{Five-stage rubric attribution.}
Figure~\ref{fig:stage_failures} separates proposing criteria from applying them. Across the two base runs, these stages account for 603 of 798 attributed disagreements (75.6\%). With the Open prompt held fixed, application errors drop from 179 to 111 at 35B (13.7\% to 8.5\% of answered slots) and from 188 to 104 at 125B (14.4\% to 8.0\%), whereas proposal errors increase from 115 to 130 and from 121 to 143, respectively. Application errors fall most at both sizes, leaving rubric proposal as the primary open bottleneck.

\begin{figure*}[!t]
\centering
\includegraphics[width=0.84\textwidth]{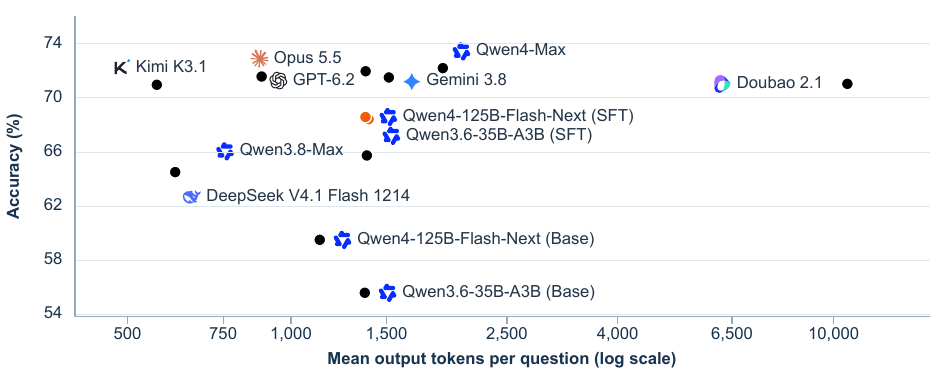}
\caption{\textbf{Grading accuracy versus mean output length on the full evaluation set.} Accuracy covers 1,302 answered targets; mean length uses questions with valid token counts (counts may include reasoning tokens). Orange dots mark 250K dual-prompt SFT models and black dots mark frontier and base models.}
\label{fig:token_acc}
\end{figure*}

\paragraph{Accuracy--token efficiency tradeoff.}
\texttt{Doubao} (71.04\% accuracy, Figure~\ref{fig:token_acc}) averages 10,601 output tokens per question, whereas 35B SFT averages 1,390 at 68.43\% accuracy (about 87\% fewer tokens, 2.61 points lower). Within the same family, SFT adds about 22 tokens at 35B and 242 at 125B. Providers report reasoning tokens differently; these counts measure length, not cost.

\subsection{SFT Scaling, Prompt Separation, and Multi-Task Failure Analysis}
\label{sec:sft-rl-results}

\begin{figure}[!b]
\centering
\includegraphics[width=0.98\columnwidth]{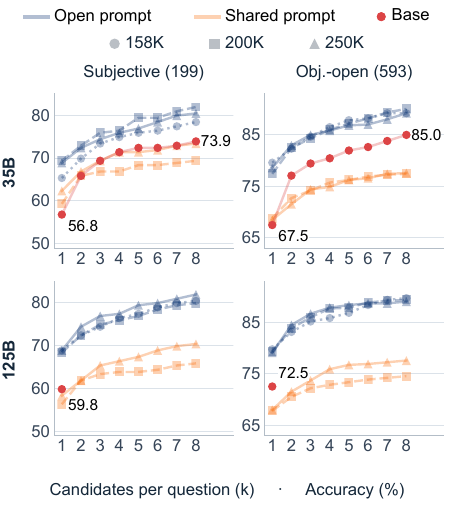}
\caption{\textbf{Candidate budget and prompt choice on Local Dev.} Red circles mark Open-prompt base models (only $k{=}1$ available for 125B base). For $k>1$, an oracle selects the best complete response per question within each checkpoint.}
\label{fig:training_curves}
\end{figure}

\paragraph{Dual-prompt SFT gains and candidate scaling.}
With the Open prompt and greedy decoding fixed (Figure~\ref{fig:pub}, Table~\ref{tab:full}), 250K dual-prompt SFT lifts correct verdicts on the 1,302 answered targets from 724 to 891 at 35B (+12.8 pts; +12.9 objective-open, +12.4 subjective) and from 775 to 893 at 125B (+9.1 pts; +8.4 objective-open, +13.7 subjective), raising Partial-F1 by +24.7--27.5 points across all three families at 35B. On Local Dev (Figure~\ref{fig:training_curves}; Appendix Figure~\ref{fig:ogb-performance}), both 250K Dual graders match 137/199 subjective verdicts at $k=1$ (vs.\ 113 and 119 for bases) and reach 160 and 163 across $k=8$ oracle candidates, beating Shared SFT by +14 and +23 matches (146 and 140).

\paragraph{Where do the extra correct verdicts come from?}
We pair pre- and post-training verdicts on all 1,302 targets from 636 questions. At 35B, SFT recovers 179 verdicts and loses 34 on 537 gold partial responses (+145), while also gaining 22 on the other 765 responses (85 recovered, 63 lost), for a net gain of 167. At 125B, 143 extra partial hits (167 recovered, 24 lost) offset 25 fewer other hits (49 recovered, 74 lost), yielding a net gain of 118. Table~\ref{tab:qualitative-sft} illustrates how a right calculation with an incorrect unit warrants partial credit.

To quantify uncertainty, we draw 10,000 paired bootstrap samples of the 636 questions with answered targets, retaining all eligible responses per sampled page to recompute the slot-accuracy difference. The percentile 95\% intervals are 9.25 to 16.38 percentage points at 35B and 6.08 to 12.17 at 125B.

\paragraph{Why can mixed accuracy conceal a loss of partial credit?}
The mixed diagnostic set contains 777 open targets and 5,217 other answered slots. At 35B, Shared and Dual SFT reach nearly identical validation losses (0.23124 and 0.23132). Under their respective inference prompts, Shared SFT attains higher mixed accuracy (87.14\% versus 80.51\%), yet it detects only 14 of 186 partial responses on Local Dev. Dual SFT detects 133, raising partial-credit F1 from 13.79\% to 69.09\%. These runs vary both training and inference instructions.

We isolate the training comparison at 125B by fixing the Open inference prompt and the 200K training budget. Switching from Dual to Shared raises mixed accuracy from 79.35\% to 87.42\%, while reducing the number of partial predictions on the open slice from 208 to eight. Of the 136 true positives under Dual, only seven survive. Shared assigns 97 of the remaining responses to \emph{incorrect} and 32 to \emph{correct} (Table~\ref{tab:partial-transitions}). Its higher mixed accuracy therefore conceals systematic undergrading of incomplete work.

\paragraph{Can additional candidates recover the missing credit?}
At the same 125B Dual checkpoint trained on 250K records, changing only the inference instruction from Open to determinate reduces partial-credit hits from 134 to one. Even an oracle selecting among eight determinate-prompt candidates matches fewer subjective verdicts than one greedy Open response (135 versus 137). The gap is larger for objective-open work (446 versus 469). The oracle selects whole responses and cannot combine slots across candidates.

\section{Related Work}
\label{sec:related-work}

\paragraph{LLM-as-a-Judge, PRMs, and rubric-based evaluation.}
Automated evaluation has progressed from pairwise judging \citep{zheng-etal-2023-judging,chen-etal-2024-mllmjudge} to rubric- and checklist-guided verification \citep{liu-etal-2023-geval,kim-etal-2024-prometheus,kim-etal-2024-prometheus2,ye-etal-2024-flask,hashemi-etal-2024-llmrubric} and step-level PRMs \citep{lightman-etal-2024-verify,wang-etal-2024-mathshepherd}, alongside atomic visual diagnosis such as PerceptionBench \citep{lin-etal-2026-perceptionbench}. Yet general rubric suites rely on ad-hoc criteria rather than a curriculum-grounded taxonomy; OpenGradeBench anchors multimodal judging in teacher-authored lesson-plan rubrics and character spans.

\paragraph{Handwritten grading benchmarks and rubric supervision.}
Text short-answer suites span SciEntsBank/Beetle \citep{nielsen-etal-2008-annotating,dzikovska-etal-2013-semeval}, LLM K--12 marking \citep{cohn-etal-2024-formative,henkel-etal-2024-grade,frohn-etal-2025-rubric,morris-etal-2025-scoring}, ShAnEL-2 and S-GRADES \citep{degraeuwe-moerman-2026-shanel,seuti-ray-choudhury-2026-grades}, SAS-Bench \citep{lai-etal-2026-sasbench}, ALICE \citep{sun-etal-2026-alice}, and BEA~2026 \citep{gombert-etal-2026-report}. Handwritten multimodal benchmarks include DrawEduMath \citep{baral-etal-2025-drawedumath}, FERMAT \citep{nath-etal-2025-vision}, CHECK-MAT \citep{khrulev-2025-check}, EDU-CIRCUIT-HW \citep{sun-etal-2026-edu}, and EduMARS \citep{zhao-etal-2026-edumars} (which supplies separated text references and explores SFT/RARG). Unlike reference-supplied benchmarks, OpenGradeBench targets reference-free single-page grading and isolates how instruction separation governs partial-credit learning under multi-task SFT.

\section{Conclusion}
\label{sec:conclusion}

OpenGradeBench evaluates whether multimodal graders can pinpoint which parts of a handwritten answer deserve credit. Across 1,302 answered targets from 660 K--12 questions, dual-prompt rubric-first SFT lifts compact 35B and 125B graders by +12.8 and +9.1 points, narrowing the gap to frontier models. Most gains come from partially correct responses (+145 at 35B, +143 at 125B), while non-partial verdicts rise by 22 at 35B and fall by 25 at 125B. Five-stage attribution shows both sizes cut criterion-application errors while increasing proposal errors. Reporting verdict-level recovery alongside accuracy exposes these trade-offs and points to rubric proposal as a key frontier for future post-training.

\section*{Limitations}

While rubric-first dual-prompt SFT already delivers substantial improvements and narrows the gap to frontier models, several promising directions remain outside the scope of this work due to compute and resource constraints. First, we focus on supervised fine-tuning and leave post-training with reinforcement learning---such as rubric-aligned online RL or criterion-verified search---to future work, where reward shaping over rubric proposal and application may yield further gains. Second, our large-scale cross-provider evaluation permits auxiliary OCR and layout inputs to decouple rubric reasoning from upstream OCR variance; conducting full end-to-end single-image evaluations across all providers and quantifying OCR-to-rubric error propagation remain important next steps. Third, OpenGradeBench focuses on Chinese K--12 non-essay schoolwork and currently performs five-stage failure attribution on verdict disagreements; extending the taxonomy to multilingual curricula, long-form essays, human-audited criterion-level matching, and six-stage earliest-failure tracing will further broaden diagnostic coverage.

\section*{Ethics and Data Governance}
All homework data are analyzed under institutional authorization with de-identified visual examples. Because authentic student handwriting and page context may contain personally identifiable information (PII), source pages and reviewer identifiers remain restricted, and benchmark distribution follows standard datasheet documentation practices \citep{bender2018statements,gebru2021datasheets}. We evaluate OpenGradeBench on 660 questions and plan to expand the dataset to approximately 1,000 questions in a subsequent release.

\bibliography{references}

\clearpage
\onecolumn
\appendix
\raggedbottom

\section{Complete Curriculum Taxonomy}
\label{app:taxonomy}

Table~\ref{tab:taxonomy-overview} lists all 45 teacher-defined answer operations across the 3 task families, 15 task groups, and 177 subject--stage paths (115 objectively scorable open, 48 subjective, and 14 wording-resolved paths). The full evaluation set spans 1,302 answered targets across Scoring-Point (500), Language-Learning (544), and Logic-Reasoning (258) families (1,141 objective-open and 161 subjective).

\begin{table}[!ht]
\centering\scriptsize
\setlength{\tabcolsep}{4pt}
\renewcommand{\arraystretch}{1.01}
\begin{tabular}{@{}lllrrr@{}}
\toprule
Family & Group & Answer operation & O & S & C \\
\midrule
Language & Word forms and meaning & Recombine character components & 1 & 0 & 0 \\
 &  & List members of a semantic category & 2 & 0 & 0 \\
 &  & Produce vocabulary and collocations & 1 & 0 & 0 \\
 &  & Select synonyms in context & 2 & 0 & 0 \\
 & Syntax and use & Imitate a sentence pattern & 2 & 0 & 0 \\
 &  & Transform or reorder a sentence & 2 & 0 & 0 \\
 &  & Diagnose and repair grammar & 2 & 0 & 0 \\
 &  & Translate across languages & 3 & 0 & 0 \\
 & Writing in context & Turn multimodal cues into a narrative & 0 & 2 & 0 \\
 &  & Compose a functional text & 0 & 4 & 0 \\
 &  & Write on a given topic & 0 & 6 & 0 \\
 &  & Complete or extend a constrained text & 0 & 4 & 0 \\
 &  & Argue a position on an open topic & 0 & 4 & 0 \\
 &  & Develop a theme from source material & 0 & 4 & 0 \\
 & Reading and appreciation & Render classical prose in modern language & 3 & 0 & 0 \\
 &  & Interpret poetic imagery and technique & 0 & 0 & 2 \\
 &  & Extract and analyze information in modern texts & 0 & 2 & 0 \\
 &  & Integrate graphic and textual evidence & 2 & 0 & 0 \\
 &  & Interpret and critique literary works & 0 & 2 & 0 \\
 & Listening and speaking & Retell spoken information & 2 & 0 & 0 \\
 &  & Respond to an oral prompt & 2 & 0 & 0 \\
Logic & Constrained answers & Construct solutions under constraints & 3 & 0 & 0 \\
 & Deduction and modeling & Analyze conditions and derive conclusions & 3 & 0 & 0 \\
 &  & Formulate an inverse modeling problem & 1 & 0 & 0 \\
 & Experimental inquiry & Design an experiment & 8 & 0 & 0 \\
 &  & Read instruments and estimate & 3 & 0 & 0 \\
 &  & Plan a procedure & 6 & 0 & 0 \\
 &  & Discuss measurement error & 4 & 0 & 0 \\
 &  & Evaluate and improve a design & 6 & 0 & 0 \\
 &  & Analyze an observation & 4 & 0 & 0 \\
Scoring points & Planning and strategy & Plan and optimize a decision & 2 & 0 & 0 \\
 & Organizing information & Identify a mathematical pattern & 2 & 0 & 0 \\
 & Data and decisions & Infer from statistics and advise & 3 & 0 & 0 \\
 & Information synthesis & Extract key meaning and features & 7 & 0 & 0 \\
 &  & Synthesize across sources & 7 & 0 & 0 \\
 &  & Trace change and infer patterns & 7 & 0 & 0 \\
 &  & Distill a theme or conclusion & 7 & 0 & 0 \\
 & Transfer and strategy & Apply a lesson to a new setting & 0 & 7 & 0 \\
 &  & Develop and refine a strategy & 0 & 7 & 0 \\
 & Causal explanation & Trace causes & 6 & 0 & 0 \\
 &  & Explain mechanisms using principles & 6 & 0 & 0 \\
 &  & Analyze factors and their relations & 0 & 0 & 6 \\
 & Judgment and evaluation & Assess effects and longer-term impacts & 6 & 0 & 0 \\
 &  & Weigh advantages and disadvantages & 0 & 0 & 6 \\
 &  & Defend a value judgment & 0 & 6 & 0 \\
\midrule
Total & 15 groups & 45 operations & 115 & 48 & 14 \\
\bottomrule
\end{tabular}
\caption{\textbf{Teacher taxonomy.} O, S, and C denote objective-open, subjective, and context-dependent curriculum paths across nine K--12 subjects. Listening is excluded from screening.}
\label{tab:taxonomy-overview}
\end{table}

\section{Annotation Protocol, Record Schema, and Human Teacher Reliability}
\label{app:annotation}

\subsection{Mutually Blinded Dual-Teacher Workflow and JSON Schema}
Two teachers submit independent annotations. A reviewer resolves differences against the scoring criteria. The record below shows the language example in Table~\ref{tab:qualitative-sft}. The question is paraphrased, the response is verbatim, and the half-open UTF-16 interval indexes the entire answer, including its period. The missing score scale is preserved.

\begin{scriptsize}
\begin{verbatim}
{
  "question": "List at least four things needed to grow peppers.",
  "task_family": "language", "verdict": "partially_correct",
  "verified_transcription": "soil and water.",
  "credited_spans": [{"utf16": [0, 15], "evidence": "soil and water."}],
  "explicit_errors": [],
  "omissions": [{"reason": "Two more valid elements are required."}],
  "max_score": null, "awarded_score": null
}
\end{verbatim}
\end{scriptsize}

\subsection{Pre-Review Teacher Agreement}
Pairing initial independent submissions on identical slots with three distinct teachers yields 331 questions (1,259 slots; Table~\ref{tab:iaa-ceiling}). Full versus partial accounts for 94 disagreements and partial versus wrong for 70; no partial label is paired with blank. Across all comparable records (571 questions, 2,237 slots), exact agreement is 79.97\% ($\kappa=0.7039$).

\begin{table}[!ht]\centering\small
\begin{tabular}{@{}lrrrrr@{}}
\toprule
A / B & Full & Partial & Wrong & Blank & All \\
\midrule
Full & \textbf{549} & 70 & 44 & 1 & 664 \\
Partial & 24 & \textbf{199} & 50 & 0 & 273 \\
Wrong & 14 & 20 & \textbf{152} & 5 & 191 \\
Blank & 1 & 0 & 4 & \textbf{126} & 131 \\
\midrule
All & 588 & 289 & 250 & 132 & 1,259 \\
\bottomrule
\end{tabular}\hspace{1em}
\begin{tabular}{@{}lr@{}}\toprule
Metric & Before review \\ \midrule
Exact agreement & 81.49\% \\
Cohen's $\kappa$ & 0.7208 \\
Macro-F1 & 80.82\% \\
Partial F1 & 70.82\% \\
Disagreement & 18.51\% \\
\bottomrule\end{tabular}
\caption{\textbf{Independent teacher submissions.} Rows and columns represent annotation positions A and B before review. The 331-question reliability sample includes blanks and is distinct from the model evaluation split.}
\label{tab:iaa-ceiling}
\end{table}

\subsection{Agreement with Reviewed Labels and Evidence Boundaries}
The two annotation positions across 331 questions involve 33 distinct teacher IDs. Of these questions, 166 (50.15\%) contain at least one initial verdict disagreement. The submission history does not identify which differences triggered review. Across 1,259 slots, the first and second submissions agree with the reviewed label on 1,129 (89.67\%) and 1,137 (90.31\%) slots. Of 233 disagreements, the reviewer adopts the first verdict in 112 cases, the second in 120 and a third verdict in one. The reviewer also changes nine of the 1,026 initially unanimous decisions. Since the reviewer sees both submissions, these rates do not estimate an independent human ceiling.

On 201 slots where both teachers give numeric scores on the same positive scale, the mean absolute difference divided by the slot maximum is 0.0882. For evidence boundaries, we require both retained annotations to match the first submitted versions (1,089 slots) and identical nonempty transcriptions (1,059 slots). We match exact start and end offsets within a slot, counting repeated intervals once. Of 759 and 495 credited intervals, 110 coincide (micro-F1 17.54\%). For errors, 36 intervals coincide out of 191 and 210 (17.96\%). Exact boundaries penalize a phrase paired with a longer clause even when both teachers credit the same idea.

\section{Formal Metric Definitions and Five-Stage Failure Attribution}
\label{app:metrics}

\subsection{Formal Metric Formulas}
Let $\mathcal S$ contain answered target slots for model evaluation. Each prediction $\hat y_s$ is compared with the reviewed teacher label $y_s^\star$; missing, unaligned, or invalid predictions map to an error state $\bot \neq \text{unanswered}$. For teacher IAA we retain all four gold categories.
\begin{align}
\text{Acc} &= \frac{1}{|\mathcal{S}|}\sum_{s \in \mathcal{S}} \mathbb{I}[\hat{y}_s = y_s^\star], \qquad
\text{Partial-F1} = \frac{2 \cdot \mathrm{TP}_{\mathrm{PC}}}{2 \cdot \mathrm{TP}_{\mathrm{PC}} + \mathrm{FP}_{\mathrm{PC}} + \mathrm{FN}_{\mathrm{PC}}}, \\
\text{nMAE} &= \frac{1}{|\mathcal{S}_{\mathrm{pred}}|}\sum_{s \in \mathcal{S}_{\mathrm{pred}}} \frac{|\hat{z}_s - z_s^\star|}{M_s}, \qquad
\text{Cov}_{\mathrm{num}} = \frac{|\mathcal{S}_{\mathrm{pred}}|}{|\mathcal{S}_{\mathrm{num}}|},
\end{align}
where $\mathcal{S}_{\mathrm{num}} \subseteq \mathcal{S}$ is the subset with image-visible maximum score $M_s > 0$ and verified reference score $z_s^\star$, and $\mathcal{S}_{\mathrm{pred}} \subseteq \mathcal{S}_{\mathrm{num}}$ is the subset where the grader emits a valid numeric score $\hat{z}_s$. For each criterion category $c \in \{\text{credit}, \text{error}, \text{omission}\}$ on slot $s$ with gold set $\mathcal{G}_{s,c}$ and predicted set $\mathcal{P}_{s,c}$, let $M^\star(\mathcal{P}_{s,c}, \mathcal{G}_{s,c})$ be the maximum-cardinality one-to-one bipartite matching size under semantic validity $m(p,g) \in \{0,1\}$. Micro-averaged Criterion Precision, Recall, and F1 are:
\begin{equation}
P_c = \frac{\sum_{s} M^\star(\mathcal{P}_{s,c}, \mathcal{G}_{s,c})}{\sum_{s} |\mathcal{P}_{s,c}|}, \qquad
R_c = \frac{\sum_{s} M^\star(\mathcal{P}_{s,c}, \mathcal{G}_{s,c})}{\sum_{s} |\mathcal{G}_{s,c}|}, \qquad
\mathrm{F1}_c = \frac{2 P_c R_c}{P_c + R_c}.
\end{equation}

\subsection{Five-Stage Attribution Protocol and Six-Stage Extension}
Across the full evaluation set (660 questions, matching Figure~\ref{fig:stage_failures}), we compare model and teacher labels on 1,302 answered targets per grader, yielding 15,624 comparisons. Of 5,056 mismatches across the 12 graders, 723 involve missing, unaligned, or non-substantive predictions; we retain these as errors in accuracy and exclude them from stage attribution. The remaining 4,333 disagreements pair two distinct labels from \emph{correct}, \emph{partially correct}, and \emph{incorrect}.

For 3,445 disagreements we have the original archived response, including every substantive disagreement for the four paired base and SFT runs. Where only a verdict survives for external models, we replay the question under the recorded prompt and decoding settings, retaining regenerated rationales only when they reproduce the original slot verdict (702 cases; 186 cases remain unassigned because 165 verdicts differ and 21 responses are missing). Before--after SFT comparisons in Section~\ref{sec:failure_diagnosis} are restricted strictly to archived responses.

Given the image, OCR, target box, teacher criteria, and anonymized rationale, \texttt{Qwen3.8-Max} (thinking disabled, $T=0$) assigns the earliest directly supported cause among 18 fine-grained codes grouped into five stages (\emph{Perception}, \emph{Understanding}, \emph{Rubric proposal}, \emph{Rubric application}, and \emph{Output}), requiring both a justification and a verbatim span from the model output. We attribute 3,779 disagreements and leave 368 reviewed cases unresolved. On paired slots, 93 of 179 application errors at 35B and 90 of 188 at 125B become correct after dual-prompt SFT, while SFT introduces application errors on 34 and 35 previously correct slots, respectively.

Across the 3,779 assigned cases, 362 concern perception, 413 understanding, 1,233 rubric proposal, 1,738 rubric application and 33 output. We report errors per 100 answered targets using 1,302 targets per grader. The coverage bars in Figure~\ref{fig:stage_failures} divide assigned cases by substantive disagreements. Overall coverage is 87.21\% (3,779/4,333). A reproduced verdict cannot establish that the original rationale was identical.

For future fine-grained error auditing, we additionally define a six-stage extension separating slot segmentation from visual perception: \textbf{(1) Visual Perception} (stem/handwriting misreading); \textbf{(2) Slot Segmentation} (missed, merged, or misindexed slots); \textbf{(3) Stem Comprehension} (task/type misinterpretation); \textbf{(4) Rubric Proposal} (omitted criteria or rejected valid alternatives); \textbf{(5) Student--Rubric Comparison} (misjudging whether student writing meets criteria); and \textbf{(6) Verdict \& Score Output} (rationale--verdict contradiction or schema violation).

\section{Training Data, Settings, and Prompt Cards}
\label{app:training}

\subsection{Data Engine QC Funnel and SFT Hyperparameters}
The QC pilot and final training mixture have different denominators. We joined the 157,647 open records in the assembly ledger to their source routing tags by record ID and verified each image key. Among the two open tags, 24,613 records carry only the subjective tag, 112,806 only the objective-open tag and 20,228 both. A record may also contain determinate slots. Table~\ref{tab:data-engine} counts all slots in each record once. The open file contains 441 null entries across 273 records before validation splitting and length filtering. The two 35B runs share examples and targets. Validation losses at step 483 differ by 0.00008.

\begin{table}[!ht]
\centering\scriptsize
\begin{minipage}[t]{0.50\linewidth}
\centering\begin{tabular}{@{}lrr@{}}
\toprule
Source or check & Records & Slots \\
\midrule
QC Pilot (raw) & 67,210 & 285,039 \\
QC Passed & 24,452 & 96,729 \\
Routed to Review & 42,758 & 188,310 \\
\midrule
Open-response source & 157,647 & 1,157,336 \\
\quad Subjective only & 24,613 & 144,452 \\
\quad Objective-open only & 112,806 & 839,452 \\
\quad Both tags & 20,228 & 173,432 \\
Determinate supplement & 92,353 & 342,699 \\
\textbf{Assembled Mixed SFT} & \textbf{250,000} & \textbf{1,500,035} \\
\bottomrule
\end{tabular}
\caption{\textbf{Pilot and SFT mixture.} Indented rows partition the open source by record-level tags.}
\label{tab:data-engine}
\end{minipage}\hfill
\begin{minipage}[t]{0.47\linewidth}
\centering
\begin{tabular}{@{}lrr@{}}
\toprule
Setting & Unified SFT & Dual SFT \\
\midrule
Epochs & 1 & 1 \\
Final step & 483 & 483 \\
Global batch size & 512 & 512 \\
Sequence limit & 16,384 & 16,384 \\
Peak learning rate & $10^{-5}$ & $10^{-5}$ \\
H20 GPUs & 32 & 32 \\
Elapsed (h:m:s) & 13:58:29 & 12:59:18 \\
Validation loss & 0.23124 & 0.23132 \\
\bottomrule
\end{tabular}
\caption{\textbf{35B SFT settings on 250K records.} Elapsed time corresponds to 447.2 and 415.6 H20 GPU-hours.}
\label{tab:hyperparams}
\end{minipage}
\end{table}

\begin{figure}[!ht]
\centering
\includegraphics[width=.66\textwidth]{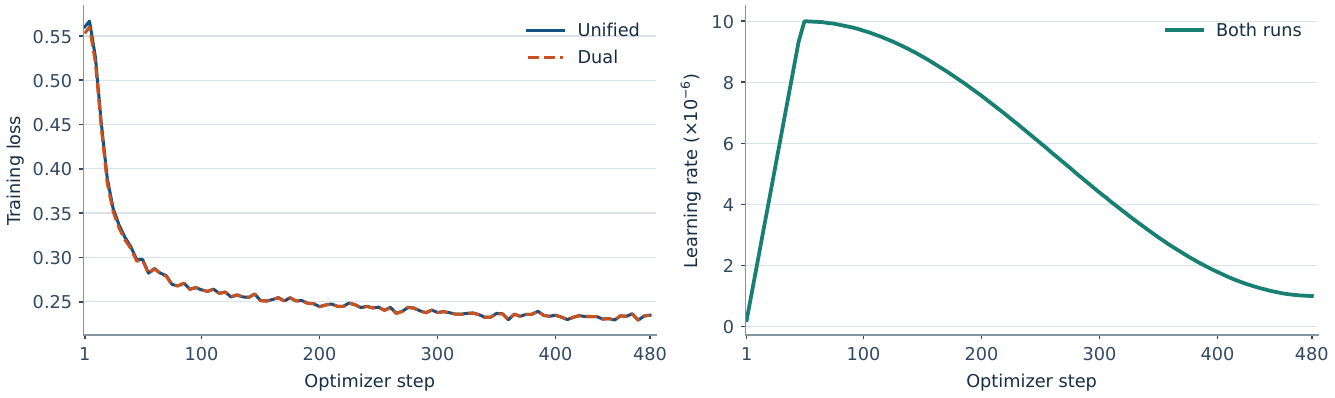}
\caption{\textbf{Training dynamics on identical 250K examples.} Left: raw training loss for Unified (solid blue) and Dual (dashed orange) instructions across 97 logged steps. Right: identical cosine learning-rate schedule.}
\label{fig:training}
\end{figure}

\subsection{Structured System Prompt Cards}
Figure~\ref{fig:prompt-templates} contrasts the training instructions with offline synthesis. Panels (a) and (b) summarize the shared and open prompts. Panel (c) translates the opening of the archived 1012 determinate instruction. Panel (d) translates an excerpt from the subjective teacher template. The synthesis archive contains multiple versions, so the excerpt describes one recorded run.

\begin{figure}[!ht]
\centering
\definecolor{hdrDark}{HTML}{3B4046}
\definecolor{cardBg}{HTML}{F7F9FC}
\definecolor{cardBdr}{HTML}{C6D1DE}
\newcommand{\promptcard}[3]{%
  \fcolorbox{cardBdr}{cardBg}{\begin{minipage}[t]{0.472\textwidth}
    \vspace{-2pt}
    \noindent\colorbox{hdrDark}{\makebox[\dimexpr\linewidth-2\fboxsep\relax][s]{%
      \textcolor{white}{\scriptsize\figfont\bfseries\,#1}\hfill\textcolor{white!80}{\scriptsize\figfont #2\,}}}
    \vspace{4pt}\par\noindent
    {\scriptsize\figfont\raggedright #3\par}
    \vspace{2pt}
  \end{minipage}}%
}
\promptcard{(a) Unified Instruction}{Shared SFT / Control}{%
Use the question and the original image to determine valid answers. Verify the candidate OCR and preserve every slot index in order. Do not repair a student's answer based on the expected result. Identify the grading regime at each index independently of surface form. Accept mathematically or semantically equivalent expressions for determinate answers; a wrong core answer cannot earn partial credit merely because some working is valid. For open or subjective responses, require independently valid content together with a substantive error or omission to award \ogbtag{blue}{partially correct}.
}\hfill
\promptcard{(b) Open-Response Instruction}{Dual SFT (157.6K Open)}{%
Establish the necessary scoring conditions and acceptable alternatives from the question and image. Read the student's final handwriting faithfully, distinguishing the stem, draft work, prior marks, and crossed-out text while keeping answer indices separate. Award \ogbtag{green}{correct} when all requirements hold, and \ogbtag{blue}{partially correct} for independently valid work paired with a wrong or missing compulsory element. An erroneous indivisible target earns \ogbtag{red}{incorrect}; an unattempted slot is \ogbtag{gray}{unanswered}. Do not propagate credit across subquestions.
}\\[6pt]
\promptcard{(c) Determinate Instruction}{Dual SFT (92.4K Det.)}{%
You are a homework grading expert. Solve the problem independently using the image and the features of the question. Read the student's final response faithfully and grade it according to the question's requirements. [\ldots] Never infer the student's handwriting from the correct answer, reference answer, context or expected answer. Do not fix the student's actual mistakes. If the writing is illegible, do not guess specific words.
}\hfill
\promptcard{(d) Offline Teacher Synthesis}{Qwen3.8-Max (NoThink)}{%
Use the question image and the student's original response to produce grading data for teacher review. The teacher's answer to this question is not provided. Output only the final JSON without your reasoning process. [\ldots] The standard answer and criteria must hold even without seeing the student's answer. [\ldots] Determine the standard independently from the image, subject knowledge and context of this question.
}
\caption{\textbf{Training and supervision instructions.} The teacher generates supervision offline. At evaluation, the grader receives neither the teacher's answer nor the annotated criteria.}
\label{fig:prompt-templates}
\end{figure}

\section{Extended Local Dev and Multi-Task SFT Diagnostics}
\label{app:extended_exp}

\subsection{Local Dev (244Q) Leaderboard, Decoding Sensitivity, and Partial-Credit Transitions}
Local Dev contains 244 questions and 777 answered targets; its 199 subjective and 593 objective-open slots overlap on 15 responses (186 gold partial-credit slots). Table~\ref{tab:local-dev-full} archives all 22 decoding, prompt, and SFT configurations on Local Dev under assisted inputs, while Table~\ref{tab:partial-transitions} tracks the 136 gold partial responses correctly identified by the 125B 200K Dual grader when switching to Shared-prompt SFT under the same Open inference prompt.

\paragraph{Decoding sensitivity.}
In Table~\ref{tab:local-dev-full}, changing the provider preset produces divergent effects across models on Local Dev: \texttt{Doubao 2.1} rises from 71.17\% (NG) to 77.99\% (TD), whereas \texttt{Gemini 3.8} drops from 75.93\% (Low-G) to 65.38\% (TD) and \texttt{Kimi K3.1} drops from 74.26\% (ND) to 61.13\% (TD). Because presets bundle reasoning budgets with sampling settings, these comparisons highlight the importance of fixed-budget decoding.

\paragraph{Paired accuracy bootstrap protocol.}
For the paired bootstrap intervals reported in Section~\ref{sec:sft-rl-results}, we sample 636 question indices with replacement per replicate from questions with answered targets (NumPy default generator, seed 2027), summing correctness differences over each sampled page's answered targets, dividing by total sampled targets, and taking the 2.5th and 97.5th percentiles across 10,000 replicates to preserve within-image dependencies.

\begin{table}[!ht]
\centering\scriptsize
\begin{minipage}[t]{0.57\linewidth}
\centering
\setlength{\tabcolsep}{3pt}
\begin{tabular*}{\linewidth}[t]{@{\extracolsep{\fill}}lrrrr@{}}
\toprule
Model / Decoding Preset & All & Subj. & Open & Partial F1 \\
\midrule
GPT-6.2-sol / TD & 75.68 & 60.80 & 80.10 & 60.67 \\
Claude Opus 5.5 / TD & 74.39 & 67.84 & 76.56 & 48.52 \\
Qwen4-Max / Low-D & 76.32 & 67.34 & 78.75 & 58.26 \\
Kimi K3.1 Pro / ND & 74.26 & 66.83 & 76.56 & 52.29 \\
Doubao Seed 2.1 Pro 260628 / TD & 77.99 & 69.35 & 80.61 & 61.63 \\
Qwen4-Max / Low-G & 75.68 & 63.32 & 79.26 & 55.65 \\
Qwen3.8-Max / NG & 74.52 & 66.33 & 76.90 & 50.84 \\
Gemini 3.8 Flash / Low-G & 75.93 & 66.83 & 78.75 & 61.13 \\
Qwen4-Max / NG & 72.97 & 61.81 & 76.39 & 53.16 \\
DeepSeek-V4.1-Flash-1214 / NG & 70.91 & 61.31 & 74.03 & 45.36 \\
Doubao Seed 2.1 Pro 260628 / NG & 71.17 & 59.30 & 74.70 & 39.11 \\
Qwen4-125B-Flash-Next / Explicit & 69.76 & 59.30 & 72.85 & 36.29 \\
Qwen4-125B-Flash-Next / Open & 69.63 & 59.80 & 72.51 & 40.16 \\
Kimi K3.1 Pro / TD & 61.13 & 42.21 & 67.28 & 46.30 \\
Qwen3.6-35B-A3B / Open & 65.12 & 56.78 & 67.45 & 29.69 \\
Gemini 3.8 Flash / TD & 65.38 & 56.28 & 68.47 & 56.10 \\
Qwen3.6-35B-A3B / Unified & 65.64 & 51.76 & 70.15 & 19.73 \\
\midrule
35B 158K / Open & 76.45 & 65.33 & 79.60 & 68.35 \\
35B 250K Shared & 66.92 & 62.31 & 68.47 & 13.79 \\
35B 250K Dual / Open & 76.45 & 68.84 & 78.58 & 69.09 \\
125B 250K Dual / Open & 77.09 & 68.84 & 79.09 & 67.68 \\
35B 240K 463 / C & 71.81 & 60.80 & 75.21 & 52.37 \\
\bottomrule
\end{tabular*}
\caption{\textbf{Archival comparison (\%) on Local Dev (244Q: 777 All / 199 Subj / 593 Open / 186 PC).} Overlapping slots count once overall; blanks excluded. NG/ND: non-thinking greedy/default; TD: thinking default; Low-G/D: low reasoning greedy/default.}
\label{tab:local-dev-full}
\end{minipage}\hfill
\begin{minipage}[t]{0.40\linewidth}
\centering
\setlength{\tabcolsep}{2pt}
\begin{tabular*}{\linewidth}[t]{@{\extracolsep{\fill}}lrrr@{}}
\toprule
Slice & Partial & Wrong & Correct \\
\midrule
Subjective & 4 & 18 & 20 \\
Obj.-open & 3 & 80 & 13 \\
\midrule
\textbf{Distinct (136)} & \textbf{7} & \textbf{97} & \textbf{32} \\
\bottomrule
\end{tabular*}
\caption{\textbf{125B paired transition matrix} for the 136 dual-trained partial-credit hits under shared-prompt SFT (fixed Open inference prompt; 2 overlapping slots). Most lost partial-credit hits (97 of 129) become undergrades.}
\label{tab:partial-transitions}
\end{minipage}
\end{table}

\subsection{Full Historical 35B and 125B Multi-Task SFT Diagnostic Tables}
\label{app:paired-details}
On Local Dev, the 35B specialist trained on 158K open examples matches its 250K dual counterpart overall (76.45\%) but scores lower on subjective slots (65.33\% vs.\ 68.84\%). At 250K, Shared and Dual validation losses differ by less than 0.0001, yet the Dual model predicts partial credit 199 times (133 hits) and the Shared model only 17 times (14 hits).

At the 239,949-record explicit-type checkpoint (step 463), 83 of 186 partial responses are recovered and 21 of the 5,217 answered slots outside the 777 open targets receive spurious partial credit. Among the 57 subjective partial responses, 27 are missed: the grader misroutes 15 of those 27 into determinate grading, returning \emph{correct} for eight and \emph{incorrect} for seven. Tables~\ref{tab:historical-sft} and~\ref{tab:historical-prompt} archive the mixed-set prompt comparisons supporting Section~\ref{sec:sft-rl-results} (2,202 questions, 6,403 slots; 5,994 non-blank slots under greedy decoding). In addition, a paired snapshot audit between two $\sim$158K 35B specialists on the 777 Local Dev target slots showed exact matches rising from 485 to 594 (+136 new matches vs.\ 27 regressions), of which 99 previously lacked parseable structured outputs and 37 corrected prior verdicts---motivating strict schema parsing and separate error accounting for missing slots.

\begin{table}[!ht]
\centering\scriptsize
\begin{minipage}[t]{0.52\linewidth}
\centering
\setlength{\tabcolsep}{2.2pt}
\begin{tabular*}{\linewidth}{@{\extracolsep{\fill}}llrrrrr@{}}
\toprule
Prompt & 35B Model & All & S-Det & C-Det & Subj. & Open \\
\midrule
Open & Base & 82.77 & 87.33 & 77.74 & 56.78 & 67.45 \\
 & Specialist SFT (158K) & 78.24 & 80.48 & 58.49 & 65.33 & \textbf{79.60} \\
 & Dual-prompt mixed (200K) & 77.39 & 79.61 & 61.13 & \textbf{69.35} & 77.40 \\
 & Dual-prompt mixed (250K) & 80.51 & 82.67 & 74.34 & 68.84 & 78.58 \\
\midrule
Shared & Base & 82.05 & 86.42 & 73.21 & 51.76 & 70.15 \\
 & Shared-prompt mixed (200K) & 86.80 & 91.35 & \textbf{83.40} & 59.30 & 68.80 \\
 & Shared-prompt mixed (250K) & \textbf{87.14} & \textbf{91.94} & \textbf{83.40} & 62.31 & 68.47 \\
\bottomrule
\end{tabular*}
\caption{\textbf{Diagnostic 35B SFT exact accuracy (\%)} on archived mixed set (5,994 / 4,380 / 265 / 199 / 593 slots).}
\label{tab:historical-sft}
\end{minipage}\hfill
\begin{minipage}[t]{0.46\linewidth}
\centering
\setlength{\tabcolsep}{1.6pt}
\begin{tabular*}{\linewidth}{@{\extracolsep{\fill}}llrrrr@{}}
\toprule
Train & Infer & Acc. & Subj.\ PC & Open PC & Spur.\ PC \\
\midrule
\multicolumn{6}{@{}l}{\textit{200K records (Subj.=57, Open=134, Other=5,217)}} \\
Dual & Obj. & 87.89 & 0.0\% (0) & 0.7\% (1) & 0.0\% (0) \\
Dual & Open & 79.35 & 73.7\% (42) & 71.6\% (96) & 4.7\% (245) \\
Dual & Shared & 80.68 & 49.1\% (28) & 59.0\% (79) & 2.3\% (121) \\
Shared & Open & 87.42 & 7.0\% (4) & 2.2\% (3) & 0.0\% (1) \\
Shared & Shared & 87.19 & 0.0\% (0) & 0.0\% (0) & 0.0\% (0) \\
\midrule
\multicolumn{6}{@{}l}{\textit{250K records (fixed dual-trained checkpoint)}} \\
Dual & Obj. & 87.75 & 0.0\% (0) & 0.7\% (1) & 0.0\% (0) \\
Dual & Open & 79.91 & 71.9\% (41) & 70.9\% (95) & 4.8\% (252) \\
Dual & Shared & 83.50 & 57.9\% (33) & 50.7\% (68) & 2.4\% (123) \\
\bottomrule
\end{tabular*}
\caption{\textbf{Diagnostic 125B prompt comparisons} showing partial-credit collapse under shared-prompt SFT.}
\label{tab:historical-prompt}
\end{minipage}
\end{table}

\subsection{Candidate Selection on Local Dev}
\begin{figure}[!ht]
\centering
\includegraphics[width=0.92\textwidth]{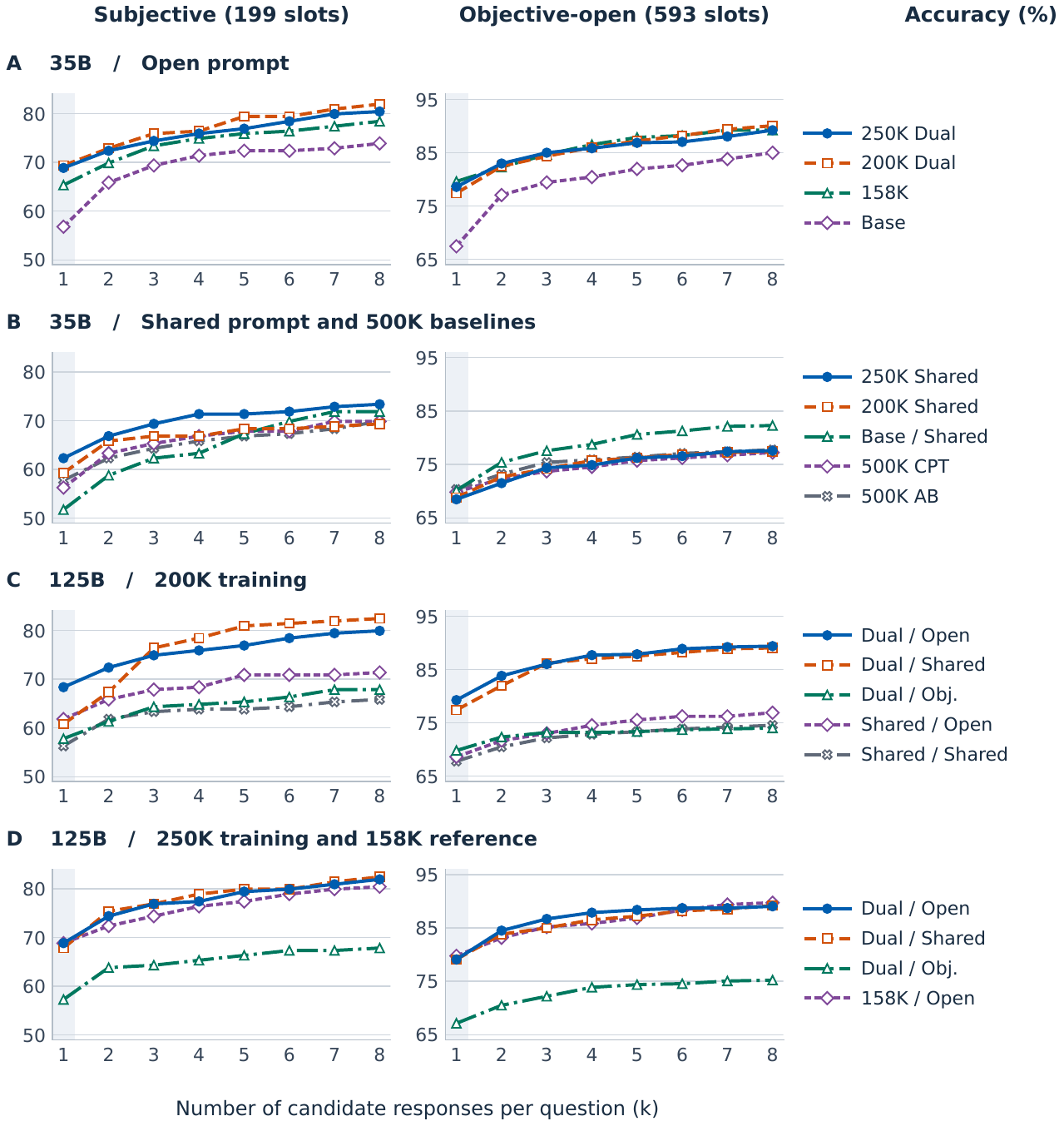}
\caption{\textbf{Grading accuracy as the candidate pool grows on Local Dev (244 questions).} The shaded column at $k=1$ shows greedy decoding; subsequent points add sampled candidates selected by a per-question oracle. A and B compare 35B variants; C and D vary the inference prompt for 125B.}
\label{fig:ogb-performance}
\end{figure}

Figure~\ref{fig:ogb-performance} compares oracle candidate selection ($k=1\dots8$) across 35B and 125B training and inference configurations on Local Dev. With the 125B Dual 250K checkpoint, even an oracle selecting among eight responses under the objective prompt matches fewer verdicts than a single greedy response under the open prompt on both subjective (135 vs.\ 137 of 199) and objective-open slots (446 vs.\ 469 of 593); under the open prompt, the 8-candidate oracle reaches 163 and 528 matches, respectively.

\clearpage
\section{Authentic Qualitative Case Studies and Error Analysis}
\label{app:cases}

\subsection{Orthogonality of Answer Uniqueness and Step Credit}
\begin{figure}[!ht]
\centering
\begin{minipage}[c]{.36\linewidth}
  \centering
  \includegraphics[width=\linewidth]{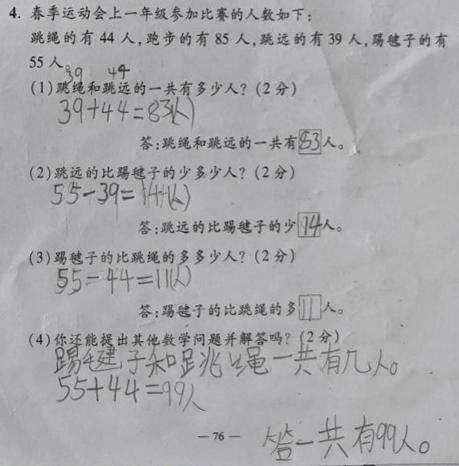}
\end{minipage}\hfill
\begin{minipage}[c]{.60\linewidth}
  \small
  \textbf{Part~1 (Determinate Objective):} \emph{How many students joined rope skipping and long jump in total?} The student computes $39 + 44 = 83$, matching the unique target result (\emph{correct}, $2/2$).\\[5pt]
  \textbf{Part~2 (Determinate Objective --- Step vs.\ Final-Answer Orthogonality):} \emph{How many fewer students did long jump than shuttlecock kicking?} Target is $55 - 39 = 16$. The student writes the right setup ($55 - 39$) but computes $14$. Teacher annotation awards $0.5$ for separately evaluated working while grading the final-answer slot as \emph{incorrect} ($0$ pts).\\[5pt]
  \textbf{Part~4 (Objectively Scorable Open):} \emph{Pose another math question using the data and solve it.} Rather than adding shuttlecock kicking and long jump ($55 + 39 = 94$), the student asks for shuttlecock kicking plus rope skipping and calculates $55 + 44 = 99$. Because all task constraints are satisfied, the teacher awards full credit (\emph{correct}, $2/2$).
\end{minipage}
\caption{\textbf{Authentic mathematics worksheet} combining determinate questions, intermediate working, and a student-posed open question.}
\label{fig:sports-case}
\end{figure}

Figure~\ref{fig:sports-case} presents an authentic primary-school mathematics worksheet showing how a single data table spans determinate equivalence (Part~1), step-credit vs.\ final-answer-slot orthogonality (Part~2), and objectively scorable open constraint checking (Part~4).

\subsection{Worked Diagnostic Error Mechanisms and Paired SFT Comparisons}
Manual inspection of our historical 35B and 125B runs exposes three concrete mechanisms even when handwriting OCR is exact: (1) \textbf{Rationale--verdict contradiction} on the English translation item (\emph{``Do you know the lyrics of the music?''}): the shared-trained 125B model credits \emph{lyrics} and describes the response as partially correct in prose, yet emits \emph{incorrect} in JSON; (2) \textbf{Omission blindness} on Chinese rhetorical-question transformation: the student includes the rhetorical marker (\emph{nandao}) but omits the mandatory ending (\emph{ma?}), which the shared-trained model over-grades as \emph{correct} without listing criteria; and (3) \textbf{Grading-unit mismatch} on determinate square area ($0.8$ vs.\ $0.81\,\mathrm{cm}^2$): the 158K open-only specialist awards \emph{partially correct} for intermediate setup on a final-answer-only slot.

Table~\ref{tab:qualitative-sft} pairs the 35B base grader with its 250K Dual checkpoint on the same three responses. We selected one recovered partial-credit verdict per family from the held-out evaluation. All three failures involve valid evidence that survives a separate error or omission. The distinction is clearest in mathematics, where the numerical result and its unit can be checked independently.
\begin{table}[!ht]
\centering\small
\setlength{\tabcolsep}{3pt}
\renewcommand{\arraystretch}{1.18}
\begin{tabularx}{\linewidth}{@{}>{\raggedright\arraybackslash}p{.135\linewidth} >{\raggedright\arraybackslash}X >{\raggedright\arraybackslash}p{.26\linewidth} ccc@{}}
\toprule
Family & Question and student work & Teacher evidence & Base & Dual & Gold \\
\midrule
Scoring criteria & Why did overseas trade flourish under the Song? The response cites government support and profitable customs revenue. & Government support earns 2/4. The answer omits technological or economic explanations such as improved navigation. & Wrong & Partial & Partial \\
\midrule
Language & List at least four things needed to grow peppers. The student writes \emph{soil and water.} & Both elements are valid. Two more are required. & Wrong & Partial & Partial \\
\midrule
Logic & How many floral wood carvings are on display? The student writes $19+7=26$ yuan. & The sum is correct. The unit denotes money instead of objects, and the concluding answer is missing. & Wrong & Partial & Partial \\
\bottomrule
\end{tabularx}
\caption{\textbf{Recovered partial credit with the Open prompt held fixed.} Both columns use greedy decoding at 35B. Questions and responses are abbreviated or translated. The evidence column summarizes the reviewed annotation. These selected cases illustrate recoveries, not their frequency.}
\label{tab:qualitative-sft}
\end{table}

\end{document}